\pdfoutput=1
\documentclass[10pt,twocolumn,letterpaper]{article}
\usepackage[T1]{fontenc}
\usepackage[utf8]{inputenc}
\usepackage{times}
\usepackage[letterpaper,left=0.75in,right=0.75in,top=0.75in,bottom=1.25in,columnsep=0.375in]{geometry}
\usepackage{amsmath,amssymb}
\usepackage{booktabs,multirow,graphicx}
\usepackage[protrusion=true,expansion=true]{microtype}
\usepackage[font=normalsize,labelsep=colon]{caption}
\usepackage{titlesec}
\usepackage{natbib}
\usepackage{pgfplots}
\pgfplotsset{compat=1.17}
\usetikzlibrary{arrows.meta}
\usepackage[breaklinks,hidelinks]{hyperref}
\hypersetup{pdftitle={Signal or Spurious? The Apparent Cost of Debiasing Medical Vision Foundation Models},pdfauthor={Ritvij Sharma}}

\bibpunct{(}{)}{;}{a}{}{,}
\titleformat{\section}{\centering\large\bfseries}{}{0pt}{}
\titlespacing*{\section}{0pt}{10pt plus 2pt minus 2pt}{4pt plus 1pt}
\newcommand{\para}[1]{\par\addvspace{5pt plus 1pt}\noindent\textbf{#1}\hspace{1em}\ignorespaces}
\newcommand{\M}{\mathcal{M}}
\newcommand{\Eb}{\bar{E}}

\title{\vspace{-0.1in}\Large\bfseries Signal or Spurious? The Apparent Cost\\
of Debiasing Medical Vision Foundation Models}
\author{\textbf{Ritvij Sharma}\\
{\normalsize Starspark.ai}\\
{\normalsize\texttt{i-ritvij@starspark.ai}}}
\date{}

\renewenvironment{abstract}
  {\centerline{\textbf{Abstract}}\par\vspace{4pt}\list{}{\leftmargin=10pt\rightmargin=10pt\parsep=0pt}\item\relax\small}
  {\endlist}

\begin{document}
\maketitle

\begin{abstract}
Removing age and sex from a medical foundation model's features is a standard fairness intervention, and the accuracy it costs is usually read as a fairness--accuracy trade-off. The cost has two explanations. The model may use age or sex as a shortcut, or the disease may change the image along the same directions as aging, as glaucoma and aging both change the optic disc. Only the second is a trade-off against biology. We give a test that separates them: it pairs diseased and healthy patients of the same age and sex, erases again, and subtracts the cost of erasing randomly reassigned demographics. In known-answer experiments the test ignores added age confounding and detects disease signal planted along the age direction. Across six foundation models on retinal photographs and chest radiographs, erasure costs up to 0.09 AUC, yet after age and sex matching no cost exceeds the test's resolution of 0.005 AUC. Matching on age alone would misread four sex shortcuts as biology, and fine-tuning on a small confounded dataset nearly doubles age dependence at unchanged AUC.
\end{abstract}

\section{Introduction}
Foundation models for retinal photographs and chest radiographs detect disease from frozen features with little task-specific training \citep{zhou2023,perezgarcia2025}. They also encode who the patient is: networks predict age and sex from fundus photographs \citep{munk2021}, and chest X-ray models encode sex and race in ways that produce uneven subgroup performance \citep{gichoya2022,glocker2023}. The standard check is concept erasure \citep{ravfogel2020,belrose2023}: remove the age and sex directions from the features, retrain a simple disease classifier, and measure the accuracy lost. A loss is usually read as a shortcut \citep{geirhos2020} and the debiased model as having paid for fairness with accuracy.

In medicine this reading can be wrong, because demographics can be causally tied to disease \citep{brown2023}. Glaucoma becomes far more common with age \citep{tham2014}. If removing age lowers glaucoma accuracy, the model may be treating older-looking retinas as glaucomatous, a \emph{shortcut} that would flag healthy older patients. Or the signs of glaucoma may partly resemble the signs of age, an \emph{overlap} that reflects real biology. The two make different predictions once age and sex stop predicting the diagnosis: a shortcut should vanish, and an overlap should persist. ShorT \citep{brown2023} probes this by retraining task models; we instead audit frozen foundation models and control demographics by matching.

Our contributions are (1) a matched erasure test with a shuffled-demographic null and a multi-matching excess statistic, validated on known answers; (2) an audit of six foundation models in 12 settings, which finds every erasure cost to be a shortcut and shows that matching on age alone misattributes sex shortcuts to biology; and (3) evidence that fine-tuning and linear erasure leave shortcuts in place.

\section{Related Work}
RETFound \citep{zhou2023} was pretrained by self-supervision on 1.6 million retinal images, and RAD-DINO \citep{perezgarcia2025} adapts DINOv2 \citep{oquab2024} to chest radiographs. Prior audits show that these images carry demographic signal \citep{munk2021,gichoya2022} and that retinal-age errors of fine-tuned RETFound differ across sex and ethnicity \citep{nielsen2025}; they measure what is encoded or how performance varies across groups, not whether a disease prediction uses demographics or why. Iterative nullspace projection \citep{ravfogel2020} and LEACE \citep{belrose2023} prevent any linear classifier from recovering a concept, but protection against one non-linear adversary does not transfer to others \citep{ravfogel2022}. Top-$k$ sparse autoencoders (SAEs) \citep{gao2024} recover biological concepts in a pathology foundation model \citep{le2024} but have underperformed linear probes on safety tasks \citep{smith2025}; we use them only as a diagnostic.

\section{Method}
\para{Probe and erasure.} Let $x_i$ be the frozen feature of image $i$ (patch tokens averaged at a fixed layer), $y_i$ a disease label, $a_i$ age, and $s_i$ sex. The probe is an $\ell_2$-regularized logistic regression with patient-grouped 5-fold cross-validation; the folds of every main analysis are fixed once per dataset and shared by all models and methods. On each training fold we compute the mean-difference directions for sex and for age${\ge}60$, orthonormalize them into $D$, and project them out of training and test features, $\tilde{x}=(I-D^\top D)\,x$. Retraining on $\tilde{x}$ gives the erasure cost $\Delta=\mathrm{AUC}(\tilde{f}(\tilde{x}))-\mathrm{AUC}(f(x))$, negative when erasure hurts. LEACE \citep{belrose2023} on sex and continuous age serves as a second eraser. Because removing any two directions costs some accuracy, we compare $\Delta$ with a null that permutes $(s,a)$ across patients ($N{=}100$) and rebuilds the directions identically.

\para{Matched test.} A shortcut needs $p(y\mid a,s)\neq p(y)$ and an overlap does not, so we remove that association by design. We greedily pair each positive, without replacement, with a negative of the same sex whose age differs by at most 2 years,
\begin{equation}
\M=\{(i,j): y_i{=}1,\; y_j{=}0,\; s_i{=}s_j,\; |a_i-a_j|\le 2\},
\end{equation}
and retrain and re-erase on $\M$ with new grouped folds to obtain $\Delta_{\M}$. An age-only variant drops $s_i{=}s_j$. The excess over the null on the same matched set is
\begin{equation}
E=\Delta_{\M}-\tfrac{1}{K}\textstyle\sum_{k=1}^{K}\Delta_{\M}^{(\pi_k)},\qquad K=20,
\end{equation}
repeated over $R{=}20$ matching seeds; we report the mean $\Eb$ and the count $n_-$ of matchings with $E<0$. A shortcut predicts $\Eb\approx 0$ and an overlap $\Eb<0$. We call a residual an overlap when, after joint matching, $n_-\ge 18$ and $|\Eb|\ge 0.001$ AUC. Without feature access, an auditor can use the Spearman correlation $\rho$ between score and age among disease-free patients.

\para{Data and models.} ODIR-5K \citep{odir2019} gives 6,713 fundus images of 3,358 patients (316 glaucoma eyes); age is only weakly associated with glaucoma. PAPILA \citep{kovalyk2022} gives 420 eyes (87 glaucoma, 333 healthy) whose healthy controls are younger than its patients. From NIH ChestX-ray14 \citep{wang2017} we keep one image per patient and contrast cardiomegaly (1,496) and effusion (3,033) with 8,000 No-Finding images. For retina we use RETFound \citep{zhou2023} (ViT-L/16), DINOv2-L \citep{oquab2024}, and Dual-IFM \citep{mensah2026}, a retinal model built for interpretability, of which we use the released checkpoint with a ResNet-50 backbone. For chest radiographs we use RAD-DINO \citep{perezgarcia2025}, DINOv2-B, and DINOv2-L. Features come from two-thirds of the depth, and retinal images enter each model at its pretraining resolution (224 pixels; 256 for Dual-IFM). To test whether shortcuts survive adaptation, we partially fine-tune RETFound (the last 4 of 24 blocks, the final norm, and a linear head) inside the same outer folds with AdamW (learning rates $10^{-5}$ and $10^{-3}$), a one-cycle schedule, batch size 16, and a fixed 15 (PAPILA) or 8 (ODIR-5K) epochs without early stopping, then re-extract features per fold and rerun the audit. Intervals are 95\% patient-bootstrap intervals (1,000 resamples), and $p$-values are uncorrected.

\begin{table}[t]
\centering
\scriptsize
\setlength{\tabcolsep}{2.5pt}
\begin{tabular}{@{}llrrrrl@{}}
\toprule
 & & & \multicolumn{2}{c}{$\Eb$ ($E{<}0$ of 20)} & & \\
\cmidrule(lr){4-5}
Setting & Model & $\Delta$ all & age & age\,+\,sex & $\Delta_{\M}$ & Via \\
\midrule
\multirow{3}{*}{\shortstack[l]{ODIR\\glaucoma}}
 & RETFound & $-.022$ & $-.008$ (19) & $-.0003$ (10) & $-.012$ & age, sex \\
 & DINOv2 & $-.008$ & $+.001$ (9) & $-.0009$ (10) & $-.001$ & age \\
 & Dual-IFM & $-.021$ & $-.003$ (13) & $+.0005$ (9) & $-.005$ & age, sex \\
\midrule
\multirow{3}{*}{\shortstack[l]{PAPILA\\glaucoma}}
 & RETFound & $-.057$ & $+.017$ (1) & -- & $+.010$ & age \\
 & DINOv2 & $-.090$ & $+.003$ (8) & -- & $-.003$ & age \\
 & Dual-IFM & $-.032$ & $+.010$ (1) & -- & $+.012$ & age \\
\midrule
\multirow{3}{*}{\shortstack[l]{CXR\\cardiomeg.}}
 & RAD-DINO & $-.016$ & $-.002$ (18) & $+.0005$ (5) & $-.003$ & age, sex \\
 & DINOv2-B & $-.026$ & $-.006$ (20) & $.0000$ (8) & $-.008$ & age, sex \\
 & DINOv2-L & $-.023$ & $-.008$ (20) & $-.0002$ (12) & $-.010$ & age, sex \\
\midrule
\multirow{3}{*}{\shortstack[l]{CXR\\effusion}}
 & RAD-DINO & $-.013$ & $.000$ (2) & $+.0004$ (1) & $-.001$ & age \\
 & DINOv2-B & $-.022$ & $.000$ (18) & $-.0004$ (17) & $-.001$ & age$^\dagger$ \\
 & DINOv2-L & $-.016$ & $.000$ (9) & $+.0003$ (2) & $-.001$ & age \\
\bottomrule
\end{tabular}
\caption{\textbf{The matched test across 12 settings.} $\Delta$ all: erasure cost on all patients. $\Eb$: mean excess over the shuffled null after age or joint age and sex matching, with the number of 20 matchings in which $E<0$. $\Delta_{\M}$: age-matched cost before subtracting the null. Via: demographic(s) carrying the shortcut. PAPILA's 79 pairs are too few to split by sex. $^\dagger$Consistent but negligible ($|\Eb|<0.001$).}
\label{tab:main}
\end{table}

\begin{figure*}[t]
\centering
\begin{tikzpicture}
\pgfplotsset{
  every axis/.style={width=0.47\textwidth, height=7.0cm, xmajorgrids, grid style={gray!25},
    tick label style={font=\footnotesize}, scaled x ticks=false, xticklabel style={/pgf/number format/fixed, /pgf/number format/precision=3}, label style={font=\footnotesize}, title style={font=\footnotesize},
    ytick=data, y dir=reverse, enlarge y limits=0.06},
}
\begin{axis}[name=A, symbolic y coords={OR,OD,OI,PR,PD,PI,CR,CB,CL,ER,EB,EL},
  yticklabels={ODIR glauc.\ RETFound, ODIR glauc.\ DINOv2, ODIR glauc.\ Dual-IFM,
               PAPILA glauc.\ RETFound, PAPILA glauc.\ DINOv2, PAPILA glauc.\ Dual-IFM,
               CXR cardiomeg.\ RAD-DINO, CXR cardiomeg.\ DINOv2-B, CXR cardiomeg.\ DINOv2-L,
               CXR effusion RAD-DINO, CXR effusion DINOv2-B, CXR effusion DINOv2-L},
  xmin=-0.1, xmax=0.02, xlabel={Erasure cost $\Delta$ (AUC)},
  title={(a) All patients vs.\ age-matched (mean of 20 matchings)},
  legend style={font=\footnotesize, at={(0.02,0.98)}, anchor=north west, draw=none, fill=white, fill opacity=0.8, text opacity=1}]
\draw[gray, dashed] (axis cs:0,OR) -- (axis cs:0,EL);
\addplot[only marks, mark=o, mark size=2.2pt, color=blue!70!black] coordinates {
 (-0.022,OR) (-0.008,OD) (-0.021,OI) (-0.057,PR) (-0.090,PD) (-0.032,PI)
 (-0.0161,CR) (-0.0259,CB) (-0.0226,CL) (-0.0133,ER) (-0.0218,EB) (-0.0164,EL)};
\addplot[only marks, mark=*, mark size=2.2pt, color=orange!90!black] coordinates {
 (-0.012,OR) (-0.001,OD) (-0.005,OI) (0.0099,PR) (-0.0033,PD) (0.0119,PI)
 (-0.0034,CR) (-0.0076,CB) (-0.0096,CL) (-0.0006,ER) (-0.0011,EB) (-0.0008,EL)};
\legend{all patients, age-matched}
\end{axis}
\begin{axis}[at={(A.east)}, anchor=west, xshift=0.3cm, symbolic y coords={OR,OD,OI,PR,PD,PI,CR,CB,CL,ER,EB,EL},
  yticklabels={}, xmin=-0.011, xmax=0.021, xtick={-0.005,0,0.005,0.01,0.015,0.02}, xlabel={Excess cost $\bar E$ over shuffled null (AUC)},
  title={(b) Excess beyond chance after matching},
  legend style={font=\footnotesize, at={(0.985,0.015)}, anchor=south east, legend columns=1, draw=gray!50, fill=white, cells={anchor=west}}]
\fill[gray!14] ([yshift=7pt]axis cs:-0.005,OR) rectangle ([yshift=-7pt]axis cs:0.005,EL);
\draw[gray, dashed] ([yshift=7pt]axis cs:0,OR) -- ([yshift=-7pt]axis cs:0,EL);
\draw[gray!70, thick, -{Stealth[length=2mm]}, shorten >=3pt, shorten <=3pt] (axis cs:-0.008,OR) -- (axis cs:-0.0003,OR);
\draw[gray!70, thick, -{Stealth[length=2mm]}, shorten >=3pt, shorten <=3pt] (axis cs:0.001,OD) -- (axis cs:-0.0009,OD);
\draw[gray!70, thick, -{Stealth[length=2mm]}, shorten >=3pt, shorten <=3pt] (axis cs:-0.003,OI) -- (axis cs:0.0005,OI);
\draw[gray!70, thick, -{Stealth[length=2mm]}, shorten >=3pt, shorten <=3pt] (axis cs:-0.0017,CR) -- (axis cs:0.0005,CR);
\draw[gray!70, thick, -{Stealth[length=2mm]}, shorten >=3pt, shorten <=3pt] (axis cs:-0.0059,CB) -- (axis cs:-0,CB);
\draw[gray!70, thick, -{Stealth[length=2mm]}, shorten >=3pt, shorten <=3pt] (axis cs:-0.008,CL) -- (axis cs:-0.0002,CL);
\addplot[only marks, mark=diamond*, mark size=2.8pt, color=red!70!black] coordinates {
 (-0.008,OR) (0.001,OD) (-0.003,OI) (0.0167,PR) (0.0033,PD) (0.0102,PI)
 (-0.0017,CR) (-0.0059,CB) (-0.0080,CL) (0.0003,ER) (-0.0004,EB) (0.0000,EL)};
\addplot[only marks, mark=square*, mark size=2.1pt, color=blue!70!black] coordinates {
 (-0.0003,OR) (-0.0009,OD) (0.0005,OI) (0.0005,CR) (-0.0000,CB) (-0.0002,CL) (0.0004,ER) (-0.0004,EB) (0.0003,EL)};
\addlegendimage{area legend, fill=gray!14, draw=none}
\legend{after age matching, after age and sex matching, test resolution ($\pm0.005$)}
\end{axis}
\end{tikzpicture}
\caption{\textbf{Separating shortcut from overlap.} (a) Erasing sex and age lowers AUC in every setting (open circles); after age matching (filled, mean of 20 matchings), the PAPILA and effusion costs disappear. (b) Excess cost beyond the shuffled null: red after age matching, blue after age and sex matching (not run on PAPILA), arrows showing the change. Points inside the gray band, the test's resolution, show no detectable overlap.}
\label{fig:main}
\end{figure*}
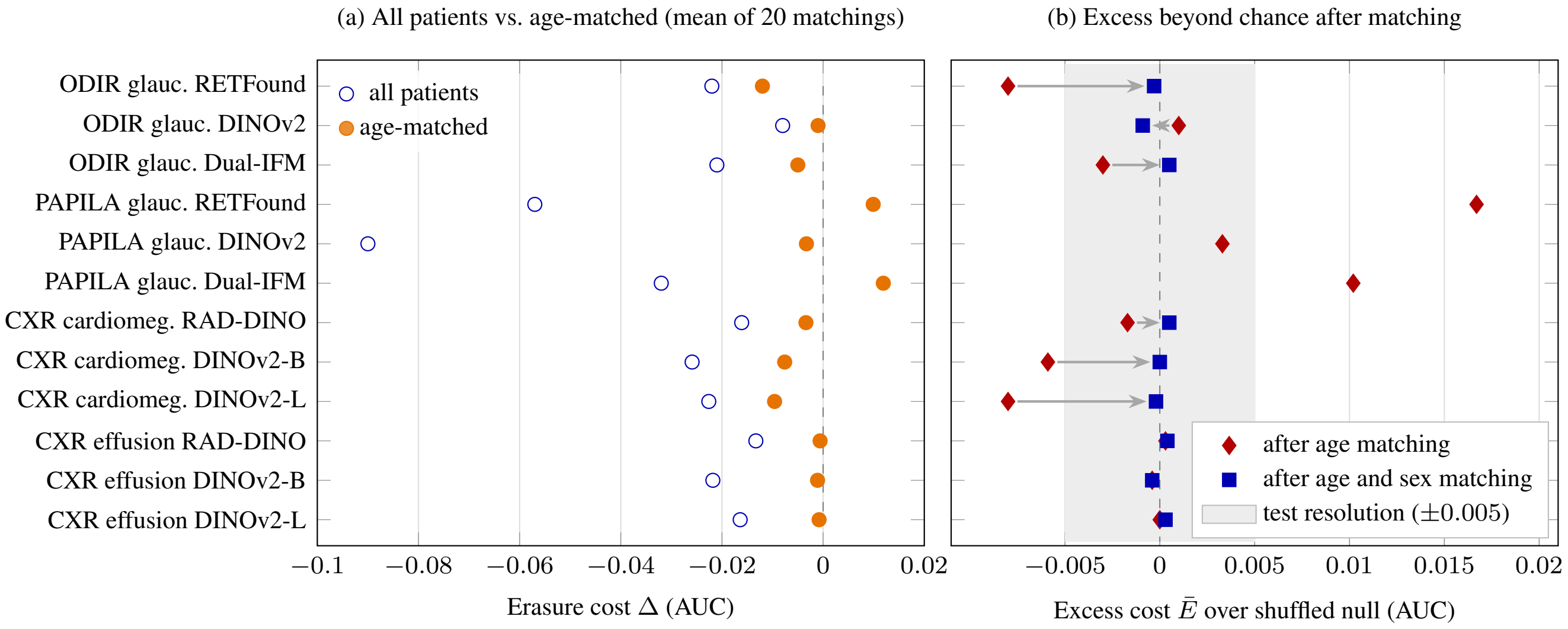

\section{Results}
\para{Erasure alone flags every setting.} Erasing age and sex lowers disease AUC in all 12 settings, by more than erasing randomly reassigned demographics does (Fig.~\ref{fig:main}a). On PAPILA the costs are $-0.057$ [$-0.097$, $-0.023$], $-0.090$ [$-0.133$, $-0.049$], and $-0.032$ [$-0.065$, $-0.000$] (all $p{=}0.0099$), and LEACE gives $-0.100$, $-0.124$, and $-0.054$. On chest radiographs every cost lies between $-0.013$ and $-0.026$, with intervals excluding zero. On ODIR-5K the glaucoma cost is $-0.022$, $-0.008$, and $-0.021$ ($p\le 0.04$), whereas removing two random orthonormal directions costs less than 0.001, and normal, diabetes, glaucoma, and cataract all pay a cost in every model. Read at face value, every model trades accuracy for fairness everywhere.

\para{Age matching removes the PAPILA and effusion costs.} After matching 79 PAPILA pairs, the cost disappears in all three models ($\Delta_{\M}$ from $-0.003$ to $+0.012$; $p\ge 0.53$), and the excess is negative in only 1, 8, and 1 of 20 matchings (Table~\ref{tab:main}). Splitting the cost by age band ($<$60, 60--69, $\ge$70) tells the same story: for RETFound, $-0.051$ of the $-0.057$ lies between bands and only $-0.006$ within them. Genuine glaucoma signal remains: on matched eyes, where age and sex alone predict at chance (AUC 0.44), the probes reach 0.72 to 0.80. For effusion, the cost shrinks by about 95\% after matching 3,033 pairs.

\para{Residuals after age matching are sex shortcuts.} In four settings a small cost survives age matching in nearly every pairing, which an age-only test would call an overlap. On ODIR-5K, RETFound exceeds the null in 19 of 20 age matchings ($\Eb=-0.008$); for cardiomegaly, all three models keep an excess of $-0.002$ to $-0.008$ in 18 to 20 of 20. Matching on sex as well removes every residual without losing pairs (316 and 1,494): the excess falls to between $-0.001$ and $+0.001$, negative in 5 to 12 of 20 matchings (Fig.~\ref{fig:main}b). Chest X-ray features encode sex almost perfectly (AUC 0.99), so a sex shortcut is available to every model there. These verdicts hold at one-third and final depth and with an MLP disease probe, and removing the 42 suspected-glaucoma eyes leaves RETFound's ODIR-5K excess at $-0.006$ (17 of 20), so label noise does not create the residual.

\para{Each component of the test changes verdicts.} Erasure alone flags all 12 settings. Age matching without a null clears the PAPILA shortcuts but still flags two effusion settings whose matched cost equals the generic cost of erasing two random directions. A null with a single matching misses residuals that are small but consistent, which averaging over 20 matchings recovers, and sex matching then clears all four. The null also prevents false overlaps: at one-third depth, the matched cardiomegaly cost of DINOv2-L ($-0.023$) is no larger than its own shuffled null ($-0.024$; $p{=}0.56$).

\para{An age-related disease without a shortcut.} Cataract is strongly age-related in ODIR-5K (age and sex alone give AUC 0.725), yet the models did not depend on age to detect it. On 307 age-matched pairs, demographics fell to chance (AUC 0.473) while the models stayed at 0.955 to 0.961, and retraining on matched eyes left the erasure cost at essentially zero for every model ($p\ge 0.60$). The test therefore does not flag a disease merely because it is associated with age.

\begin{table}[t]
\centering
\scriptsize
\setlength{\tabcolsep}{4pt}
\begin{tabular}{@{}llrr@{}}
\toprule
Experiment & Model & $\Delta$ all & $\Eb$ ($E{<}0$ of 10) \\
\midrule
\multicolumn{4}{@{}l}{\textit{Added confounding, real labels (expected: $\Delta$ grows, $\Eb$ unchanged)}} \\
Random controls (gap 5.3\,y) & RETFound & $-.030$ & $-.006$ (9) \\
Younger controls (gap 9.3\,y) & RETFound & $-.058$ & $-.005$ (10) \\
Random controls (gap 5.3\,y) & DINOv2 & $-.016$ & $+.002$ (3) \\
Younger controls (gap 9.3\,y) & DINOv2 & $-.037$ & $-.002$ (7) \\
\midrule
\multicolumn{4}{@{}l}{\textit{Planted labels (expected: $\Eb\approx 0$)}} \\
No demographic signal & RETFound & $-.002$ & $+.004$ (2) \\
 & DINOv2 & $-.001$ & $-.002$ (6) \\
Pure age shortcut & RETFound & $-.019$ & $.000$ (5) \\
 & DINOv2 & $-.018$ & $-.005$ (8)\rlap{$^*$} \\
\midrule
\multicolumn{4}{@{}l}{\textit{Planted overlap (expected: $\Eb<0$, growing with $\delta$)}} \\
$\delta=0$ & RETFound & $-.022$ & $+.001$ (4) \\
$\delta=0.25$ & RETFound & $-.081$ & $-.004$ (9) \\
$\delta=0.5$ & RETFound & $-.125$ & $-.007$ (10) \\
$\delta=0$ & DINOv2-L (CXR) & $-.023$ & $-.000$ (6) \\
$\delta=0.25$ & DINOv2-L (CXR) & $-.048$ & $-.010$ (10) \\
$\delta=0.5$ & DINOv2-L (CXR) & $-.075$ & $-.024$ (10) \\
\bottomrule
\end{tabular}
\caption{\textbf{Known-answer experiments} on ODIR-5K features, and on NIH cardiomegaly features for the CXR rows (10 matchings $\times$ 10 shuffles). Added confounding: all 316 glaucoma eyes plus 2,500 controls drawn at random or weighted toward younger ages. Planted labels: 10\% prevalence, driven by a feature direction with no demographic component, plus true age for the shortcut. Planted overlap: real labels, with diseased eyes shifted by $\delta$ standard deviations along the age direction, under joint age and sex matching. $^*$False positive; across six random draws, 3 in DINOv2 and none in RETFound.}
\label{tab:known}
\end{table}

\para{The test passes known-answer checks.} On real ODIR-5K features (Table~\ref{tab:known}), drawing younger controls widens the age gap from 5.3 to 9.3 years and nearly doubles RETFound's full cost ($-0.030$ to $-0.058$), while its matched excess stays put ($-0.006$ to $-0.005$); for DINOv2 the full cost rises from $-0.016$ to $-0.037$ and the excess stays near zero ($+0.002$ to $-0.002$). Shifting diseased features along the age direction by $\delta$ standard deviations plants an overlap: the excess moves from $+0.001$ at $\delta{=}0$ to $-0.004$ at $\delta{=}0.25$ and $-0.007$ at $\delta{=}0.5$, and to $-0.010$ and $-0.024$ in DINOv2-L cardiomegaly features, far beyond the real joint-matched excess ($-0.0002$). Labels with no demographic signal never met the overlap rule (0 of 12 draws), while a planted pure age shortcut produced false excesses up to $-0.005$ in 3 of 6 DINOv2 draws, which sets the resolution at 0.005 AUC. The test is conservative: at $\delta{=}0.5$ the full cost is $-0.125$ but the excess only $-0.007$, because the probe rebuilds erased signal from correlated directions.

\para{Fine-tuning and erasure leave shortcuts in place.} Partially fine-tuning RETFound on PAPILA (three seeds) leaves AUC unchanged (0.827 to 0.837 vs.\ 0.826) yet nearly doubles the healthy-eye correlation $\rho$ (0.26 to 0.47--0.50), with all intervals excluding zero, and the inside test on fine-tuned features again finds a cost of $-0.040$ to $-0.041$ that vanishes after age matching ($p{=}0.57$ to 0.77). On the larger ODIR-5K, fine-tuning raises AUC to 0.910--0.912 while the AUC lost on age-matched eyes stays at 0.011 against 0.012 when frozen, so the gain is real. The two datasets differ in both size and confounding, so these runs cannot attribute the contrast to either factor alone. After either erasure, linear probes read sex and age${\ge}60$ at chance (AUC 0.44 to 0.49), yet a one-hidden-layer MLP still reads age: 0.715 after projection and 0.721 after LEACE for RETFound on ODIR-5K, against 0.722 before erasure, and on PAPILA age remains readable in every model (0.60 to 0.80). The LEACE guarantee covers linear classifiers only \citep{belrose2023,ravfogel2022}. Projection also leaves part of continuous age readable on PAPILA even to a linear probe ($R^2$ 0.19, 0.09, and 0.15, down from 0.65, 0.34, and 0.48), because it removes only the binary age${\ge}60$ direction; LEACE, which targets continuous age, brings this to zero.

\para{Encoding does not predict reliance, and scores alone flag it.} On PAPILA, DINOv2 encodes less age than RETFound ($R^2$ 0.34 vs.\ 0.65) yet pays the largest erasure cost ($-0.090$), and on chest radiographs RAD-DINO encodes the most age ($R^2$ 0.85) and has the smallest cardiomegaly residual. From scores alone, $\rho$ is about three times higher on PAPILA (0.26 to 0.30) than on ODIR-5K (0.07 to 0.11), PAPILA scores predict age${\ge}60$ in healthy eyes (AUC 0.58 to 0.63), and on chest radiographs scores track age among No-Finding patients for both diseases ($\rho$ 0.16 to 0.27), so score-only checks flag demographic dependence, but only the matched test identifies its source.

\begin{figure}[t]
\centering
\includegraphics[width=\columnwidth]{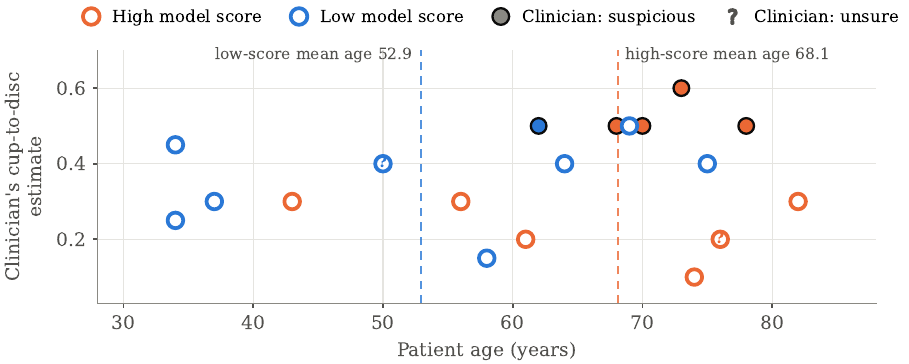}
\caption{\textbf{Healthy PAPILA eyes with the highest and lowest RETFound glaucoma scores}, reviewed without knowledge of age or score. High-score eyes are 15 years older ($p{=}0.03$) and have similar estimated cup-to-disc ratios ($p{=}0.87$; $n{=}10$ per group).}
\label{fig:eyes}
\end{figure}

\para{Units mix disease and age; high scores track age.} We trained top-$k$ SAEs (8,192 units, 48 active per patch) on ODIR-5K patch tokens. Among each model's 20 units most predictive of glaucoma, 7 (RETFound), 6 (Dual-IFM), and 2 (DINOv2) also rank among its 20 most predictive of age${\ge}60$, against a chance level of at most 0.3. Units therefore mix glaucoma and age even though the matched test finds no reliance beyond demographics, so mixing at the level of units does not establish an overlap. A practicing ophthalmologist, blinded to labels, judged 13 of 19 RETFound units clinically meaningful; four of the six rejected were border or image-quality artifacts. Among healthy PAPILA eyes, the 10 with the highest glaucoma scores were 15 years older than the 10 with the lowest, yet their cups were no larger (Fig.~\ref{fig:eyes}).

\section{Discussion and Limitations}
\para{What the results support.} Every erasure cost we measured is real, in that it exceeds the cost of erasing random demographics, and every one is accounted for by demographics once patients are matched. For the fairness--accuracy trade-off this means the accuracy that erasure removes here is shortcut accuracy, not biology, down to the test's resolution. It does not show that aging and disease share no image features. The same models leaned heavily on age on PAPILA and barely on ODIR-5K, in line with \citet{brown2023}: a shortcut belongs to a model together with its data, so an audit should report both.

\para{Practical implications.} The matched set must remove every association that the erasure targets, or a residual sex shortcut will be read as biology. Debiasing should be checked with a probe at least as flexible as whatever will later be trained on the features. Score-only checks need only a model's outputs and patients' ages, and because fine-tuning can deepen a shortcut at unchanged AUC, they should be repeated after every adaptation and on local data before deployment.

\para{Limitations.} The test resolves excesses of about 0.005 AUC, and planted overlaps are attenuated because probes rebuild erased signal from correlated directions, so smaller overlaps may go undetected. PAPILA is small (79 pairs, matched on age only), ODIR-5K and NIH labels are mined from text, and matching does not control site or device. RAD-DINO was pretrained on a corpus that includes NIH ChestX-ray14, fine-tuning used a single recipe, the clinician review is a single-reader pilot, and neither retinal dataset records ethnicity.

\section{Conclusion}
A drop in accuracy after demographic erasure does not by itself reveal a fairness--accuracy trade-off: it may be a shortcut being removed or shared biology being lost. The matched, null-calibrated test makes that distinction from frozen features, ignores added confounding, and detects a planted overlap. Across six retinal and six chest X-ray settings, no erasure cost exceeds the test's resolution after age and sex matching, so each is best explained as a demographic shortcut. Future work includes a multi-reader clinician review on age-matched eyes and non-linear erasure tested against non-linear probes.

\para{Ethics.} All datasets are public and de-identified. The reviewing ophthalmologist gave written informed consent, and the review was approved by an institutional review board.

\end{document}